%% file: main.tex
\documentclass[letterpaper,twocolumn,10pt]{article}
\usepackage{usenix}

\usepackage[english]{babel}

\usepackage{blindtext}
\usepackage{tikz}
\usepackage{amsmath}

\usepackage{filecontents}

\usepackage{tikz}
\usepackage{xcolor}
\usepackage{xspace}
\usepackage{tikz}
\usepackage{pifont}
\usepackage[english]{babel}
\usepackage{blindtext}
\usepackage{lipsum}

\usepackage[ruled,vlined,linesnumbered]{algorithm2e}
\usepackage{booktabs}

\usepackage{filecontents}
\usepackage{xspace}
\usepackage{xcolor}
\usepackage{hhline}
\usepackage{multirow}
\usepackage{soul}

\usepackage{array}
\usepackage{comment}
\usepackage{listings}
\usepackage{dsfont}
\usepackage{algorithmic}
\usepackage{xurl}
\usepackage{setspace}
\usepackage[flushleft]{threeparttable}
\usepackage{enumerate}
\usepackage{float}
\usepackage{subcaption}
\usepackage{graphicx}
\usepackage{breqn}
\usepackage{enumitem}

\usepackage{caption}
\usepackage{ltablex}

\usepackage{ifluatex}

\usepackage{outlines}

\usepackage{comment}
\usepackage{amsmath, amssymb}
\usepackage{booktabs}
\usepackage{tabularx}
\usepackage{subcaption}

\input{macros}

\begin{document}

\newcommand*{\affmark}[1][*]{\textsuperscript{#1}}
\newcommand*{\affaddr}[1]{#1}

\title{ Mixture of Components (\name): Composable Models and Efficient Serving for Long-Horizon Physical AI Inference}

% \pagenumbering{gobble}

\author{
\vspace{0.2em}\\
{\rm Siddhant Ray}$^{1}$,
{\rm Ganesh Ananthanarayanan}$^{2}$,
{\rm Xenofon Foukas}$^{2}$,
{\rm Sanjeev Mehrotra}$^{2}$\\
{\rm Bozidar Radunovic}$^{2}$,
{\rm Nick Feamster}$^{1}$,
{\rm Junchen Jiang}$^{1,3}$\\[0.2em]
$^{1}$University of Chicago \quad
$^{2}$Microsoft \quad
$^{3}$Tensormesh Inc.\\[1em]
}

\maketitle

\pagestyle{plain}
\input{sec_abstract}
%-------------------------------------------------------------------------------
\input{sec_intro}

\input{sec_background}
\input{sec_motivation}

\input{sec_design}

\input{sec_implementation}

\input{sec_evaluation}

\input{sec_related_work}
\input{sec_conclusion}
% %-------------------------------------------------------------------------------
\bibliographystyle{plain}
\bibliography{main}
% \bibliography{\jobname}
% \clearpage

\pagebreak
\appendix
% \input{sec_appendix}
%%%%%%%%%%%%%%%%%%%%%%%%%%%%%%%%%%%%%%%%%%%%%%%%%%%%%%%%%%%%%%%%%%%%%%%%%%%%%%%%
\end{document}

%% file: macros.tex
\definecolor{darkkhaki}{rgb}{0.74, 0.72, 0.42}

\newcommand{\name}{MoC\xspace}
\newcommand{\sysname}{MoC-Serve\xspace}

\newcounter{packednmbr}
\newenvironment{packedenumerate}{\begin{list}{\thepackednmbr.}{\usecounter{packednmbr}\setlength{\itemsep}{0.5pt}\addtolength{\labelwidth}{-4pt}\setlength{\leftmargin}{2ex}\setlength{\listparindent}{\parindent}\setlength{\parsep}{1pt}\setlength{\topsep}{0pt}}}{\end{list}}
\newenvironment{packeditemize}{\begin{list}{$\bullet$}{\setlength{\itemsep}{0.5pt}\addtolength{\labelwidth}{-4pt}\setlength{\leftmargin}{2ex}\setlength{\listparindent}{\parindent}\setlength{\parsep}{1pt}\setlength{\topsep}{2pt}}}{\end{list}}

\newcommand{\eg}{{\it e.g.,}\xspace}

\newcommand{\etc}{{\it etc,}\xspace}

\newcommand{\mypara}[1]{\vspace{0.05cm}\noindent{\bf {#1}:}~}

\newcommand{\myparaq}[1]{\smallskip\noindent{\bf {#1}?}~}

\definecolor{backcolour}{rgb}{0.96,0.96,0.96}
\definecolor{codegray}{rgb}{0.5,0.5,0.5}
\definecolor{deepblue}{rgb}{0,0,0.6}
\definecolor{deepred}{rgb}{0.6,0,0}
\definecolor{deepgreen}{rgb}{0,0.5,0}
\lstdefinestyle{mystyle}{
    backgroundcolor=\color{backcolour},   
    commentstyle=\color{codegreen},
    morekeywords={self, True},
    keywordstyle=\color{deepblue},
    numberstyle=\tiny\color{codegray},
    emph={MyClass,__init__,EncodingType,Image},
    emphstyle=\color{deepred},
    stringstyle=\color{deepgreen},
    basicstyle=\ttfamily\footnotesize,
    breakatwhitespace=false,         
    breaklines=true,                 
    captionpos=b,                    
    keepspaces=true,                 
    numbers=left,                    
    numbersep=5pt,                  
    showspaces=false,                
    showstringspaces=false,
    showtabs=false,                  
    tabsize=1
}

\usepackage{tcolorbox}
\tcbuselibrary{listings, skins, breakable, xparse, theorems}
\usepackage{xfrac}

%% file: sec_abstract.tex
\begin{abstract}
    Physical AI applications increasingly rely on fleets of robots executing long-horizon tasks, which contain individual milestones with different computational requirements. Serving these tasks using a single generalist model is inefficient as expensive models waste compute on simpler milestones, while lightweight models compromise reliability on harder ones. While milestone-specific models can improve the tradeoff between inference latency and task success, serving them independently incurs redundant model weight storage, fragmented batching, and costly model switching delays.

    We present Mixture of Components (\name), a new, modular model architecture for physical AI, that enables component sharing and specialization within a unified model. We instantiate our \name with a shared backbone and heterogeneous, specialized action heads, with an inbuilt routing layer to select heads matching milestone requirements. This preserves specialization, enables shared-backbone batching, and reduces memory and model switching overheads. To serve \name under limited GPU memory deployments, we develop \sysname, which employs an \emph{affinity-aware component management policy} to anticipate future requirements and manage GPU residency. Its scheduler combines estimated milestone execution times, component usage, and loading delays to \emph{jointly} schedule tasks with component management for inference.
    Across a range of real and simulator long-horizon robotic workloads, \name and \sysname improve successful task completion rates by $1.38-3.39\times$ and reduce task completion latency by $1.26-3.33\times$ compared to existing model-serving baselines.
\end{abstract}

%% file: sec_intro.tex
\section{Introduction}
\label{sec:intro}

Physical AI applications increasingly target fleets of robots
performing open-world tasks in shared environments
(\eg households, office spaces, \etc)~\cite{brohan2023rt1,black2025pi05}.
Recent efforts have demonstrated large-scale orchestration of 
robot fleets for everyday tasks~\cite{autort2024, herzog2023deeprl}. Most of these tasks are long-horizon, involving multiple sub-tasks (which we refer to as \emph{milestones}) that must be completed sequentially or in coordination.These milestones require varying amounts of computation to achieve reliable execution. As robot fleets scale, maximizing successful task completion rates while minimizing latency and compute waste becomes increasingly challenging. Addressing this challenge requires rethinking both the architecture of physical AI models and the systems that serve them.

A common paradigm in models for Physical AI is combining ``action models'', which generate actions for robotic tasks, with a backbone model responsible for understanding the environment and task requirements. Vision-language-action (VLA) models and World-Action Models (WAMs) (more in \S \ref{sec:background}) are prominent model architectures for robotic tasks~\cite{hou2026worldmodelrobotlearning,kim2024openvlaopensourcevisionlanguageactionmodel}. Due to power considerations and size limitations, these models can be deployed on GPU servers which stream actions to the robot fleet, rather than as on-device accelerators~\cite{pohland2026offloadoverloadplatformmeasurement}. As these servers concurrently support robots executing different tasks and milestones, action generation cost becomes critical to scaling inference across the fleet.

While generalist models (\eg VLAs) have demonstrated the ability
to execute complex, long-horizon robotic tasks~\cite{black2025pi05}, relying on a single model for every milestone across a fleet can be inefficient. An expensive generalist model often wastes compute on simpler milestones, while lightweight models can achieve comparable success with substantially lower inference latency on certain tasks~\cite{wen2024tinyvla} but compromise reliability on others. Existing models exhibit complementary strengths and varying success rates across tasks~\cite{zhang2025benchmarking,lei2026vlasastools}. This heterogeneity motivates serving multiple specialized models for the fleet by dynamically choosing models that meet the reliability needs of each milestone at minimal cost(\S\ref{sec:motivation}). This reduces wasted computation and improves task completion rates.

However, serving a multiple heterogeneous such models independently incurs substantial resource overhead, which can outweigh the compute savings from specialization. Independently deployed models often contain redundant components, such as identical backbones or action heads, resulting in redundant model storage and fragmented batching opportunities. Further, moving models between limited GPU HBM and larger DRAM incur costly loading overheads that stall task execution. For instance, transferring the BF16 weights of a 7B-parameter
VLA (\eg OpenVLA~\cite{kim2024openvlaopensourcevisionlanguageactionmodel})
over a PCIe Gen4 interconnect at 25 GB/s takes
approximately 560 ms, over 7$\times$ the action-chunk inference
latency (76 ms~\cite{kim2025openvlaoft}). Thus, we need an \emph{efficient design} that preserves specialization while reducing redundant resource usage and model switching costs.

To address these challenges, we ask, \emph{Can multiple models be composed into a unified, logical model?} An opportunity lies in the modular structure of physical AI models, where reusable components can be shared across specialized models. For example, in both VLAs and WAMs, the respective backbone learns representations of the task and environment, while heterogeneous action heads generate physical-space actions from these representations. This modularity creates an opportunity to preserve specialization in physical robot action generation while sharing reusable model components.

Motivated by this, we introduce Mixture of Components (\name), a general composed model architecture for Physical AI that enables component sharing and specialization. The \emph{key idea} behind the \name design is to support the selection and replacement of individual \emph{model components} rather than switching the \emph{whole model}. While this design is applicable to all model components (\eg backbones, planners and encoders), our profiling reveals that, even with a fixed backbone, lightweight action heads can match the success rates of more expensive action heads on up to 50\% of milestones while reducing inference latency by 2.5$\times$ (more in \S\ref{sec:motivation}).

\emph{In this work}, we therefore instantiate our \name with a shared backbone and multiple heterogeneous action heads, specializing action generation in both VLAs and WAMs.\footnote{This differs from conventional Mixture-of-Experts (MoE)~\cite{jacobs1991adaptive,shazeer2017outrageously} models, where experts typically have identical architectures and perform the same type of computation, but may specialize in different subsets of inputs.} The architecture incorporates a trained \emph{inbuilt} router that, at inference time, selects an action head to maximize milestone success while minimizing inference latency. While independently deployed models can use an external router to select the ``best model'', they require serving separate model instances, incurring redundant weight storage, fragmented batching, and costly model switches. In contrast, our \name integrates routing and heterogeneous action generation within a jointly trained architecture, enabling representation reuse for routing, shared-backbone batching, and lower memory and switching costs while preserving specialization across milestones.

Our \name model, while sharing a backbone, still maintains multiple action heads and often has a larger memory footprint than a single generalist model. Under limited GPU HBM settings, keeping all heads resident on the GPU reduces the memory available for batching and concurrent robot inference, limiting task completion rates. Conversely, swapping action heads into and out of GPU memory introduces loading delays, although these transfers are faster than swapping entire models. Thus, to realize the full potential of our \name, we need a \emph{smart system} to manage action head residency against concurrent, batched inference and swapping overhead.

Long-horizon tasks create a natural opportunity to manage components (\eg action heads) selectively, avoiding unnecessary swaps that stall tasks requiring only a subset of heads. Since these tasks consist of multiple milestones, their dependencies provide opportunities to predict upcoming action head
requirements, while different robots may reuse the same
heads. For this, we design \sysname, which has a \emph{co-affinity-aware} action head management policy (\S \ref{ssec:head management}) that \emph{smartly} decides which heads should remain on the GPU and when they should be offloaded, considering upcoming demands across the fleet.

In addition to action head management, task-aware scheduling is key to achieving high task completion rates across the robot fleet. Different long-horizon tasks have varying numbers of milestones, durations, and dependencies, and create opportunities to exploit task structure in scheduling inference requests. However, scheduling must operate \emph{jointly} with action head management: scheduling a milestone whose head has been evicted incurs loading delays, potentially outweighing the gains from selecting a faster model. Similarly, evicting action heads without considering the head choices of upcoming milestones can introduce stalls in the robot's execution. To solve this, \sysname jointly considers estimated milestone duration, current and anticipated action head demand, and loading delays to coordinate task scheduling with action head management (\S\ref{ssec:scheduler}), to minimize unnecessary action head swaps and improve task completion rates.

We evaluate our \name and \sysname across four robotic simulation benchmarks (LIBERO, RoboTwin, SimplerEnv, and RoboCasa365) and real-world tasks on an SO-101 robotic arm. Compared to static backbone-action head models, \name achieves $1.41-2.68\times$ higher task completion rates without increasing action chunk generation compute or latency. By jointly scheduling
tasks and managing action head residency, \sysname further improves task completion rates by $1.38-3.39\times$ and reduces end-to-end task
latency by $1.26-3.33\times$ compared to baselines like FCFS scheduling in LLM systems (\eg vLLM~\cite{kwon2023efficient}, SGLang~\cite{zheng2024sglang}), dependency-aware scheduling (Parrot~\cite{lin2024parrot}), and resource-aware scheduling (Tetris~\cite{grandl2014tetris}). \sysname's gains are particularly pronounced under high serving loads and tight GPU memory budgets, which highlights the importance of jointly managing inference concurrency and action head residency on the GPU. 

In summary, we make the following contributions. \textbf{(1)} We identify efficiency opportunities arising from milestone level model selection
(\S\ref{sec:motivation}) and design \name, a composable physical AI model architecture that enables component reuse and dynamic action head selection through a trained router. \textbf{(2)} We develop \sysname, a serving system that jointly optimizes task scheduling and affinity-aware action head
management to balance GPU memory residency and batched inference.
\textbf{(3)} We implement and evaluate \name and \sysname
across multiple robotic workloads in simulation and on a physical robot, to demonstrate feasibility and performance gains.

%% file: sec_background.tex
\section{Background}
\label{sec:background}

\subsection{Physical AI Models}
\label{ssec:bg_physical_ai}

Physical AI models map visual observations, language instructions, and robot state to actions in the robot's task space. A common architectural design comprises two logical components: a backbone model for environment and task perception, and an action head for generating executable robot actions. Two prominent classes of these models are Vision-Language-Action (VLA) models and World-Action Models (WAMs).

\mypara{Vision-language model (VLM) backbones} The VLM backbone processes camera images and language instructions using visual encoders and language model layers to produce representations that capture scene context and task semantics. Pretraining on large-scale vision and language data provides visual and semantic knowledge, which is subsequently adapted to robotic control using collected demonstrations. For example, OpenVLA and $\pi_0$ build robotic policies on top of pretrained VLMs, while GR00T N1 couples a vision-language reasoning module with a motor-action generator~\cite{kim2024openvla,black2024pi0,bjorck2025grootn1}.

\mypara{World model (WM) backbones} Beyond VLM-based policies, Physical AI also uses video-pretrained models to capture how the environment changes in response to actions. Video world models predict future observations or
latent visual states from past observations and, in some designs, candidate actions. Such predictions can support planning or simulation, but a video predictors alone can not usually produce executable robot commands. \emph{World-Action Models} (WAMs) connect this predictive capability to control by learning to generate actions alongside, or from, predicted world evolution. For example, DreamZero jointly models future video and robot
actions using a pretrained video diffusion backbone~\cite{ye2026worldactionmodels}. Cosmos policy~\cite{kim2026cosmospolicy} and OpenWAM~\cite{yu2026openwam} adapt  video models and add action heads to predict actions, future visual states within a common latent-generation framework. 

\mypara{Action head architectures} Both VLM and WM backbones can be coupled with action heads that map backbone representations to low-level robot commands, such as end-effector motion, joint targets, or gripper states. Rather than predicting only the next command, many policies generate an \emph{action chunk}, a sequence of commands that can be executed over several control steps. Existing designs differ in how they represent and decode these actions. \emph{Regression} heads directly predict continuous action values, typically in parallel, as in OpenVLA-OFT~\cite{kim2025openvlaoft}. \emph{Autoregressive} decoders represent actions as discrete tokens and predict them sequentially, as in OpenVLA~\cite{pertsch2025fast}. \emph{Diffusion} and \emph{flow-matching} heads instead iteratively transform noisy action trajectories into continuous action chunks, as in GR00T and $\pi_0$, respectively~\cite{bjorck2025grootn1,black2024pi0}.

These choices lead to different inference characteristics: regression can produce a chunk in a single decoding pass, autoregressive generation incurs sequential token dependencies, and diffusion or flow matching performs multiple refinement steps. Thus, even with the same backbone, different
action head architectures can have substantially different accuracy outcomes,
compute requirements and memory footprints.

\subsection{Physical AI Inference Systems}
\label{ssec:pai_sys}

While other AI workloads (\eg LLM serving) mainly optimizes the latency and throughput of generating responses of incoming requests, physical AI inference requires an additional feedback loop with the external world. Typically, a robot observes its environment, requests an action sequence, executes some or all of that sequence, and obtains new observations for subsequent inference. 

Robots often execute a previously generated action chunk while the next inference runs asynchronously. Unlike a text response, a robot action is conditioned on an environment that can change during both generation and execution. Longer action-execution horizons reduce inference frequency but risk acting on stale observations, while shorter horizons improve responsiveness at the cost of more inference calls. Earlier systems~\cite{dai2026kairosscalableservingphysical} demonstrate that these generate execute dependencies must be explicitly considered by the serving system.

Physical AI serving is constrained by deployment environments. Running computation on-board can exceed a robot's compute, memory, or energy budget, motivating inference offloading to edge or shared GPU servers. Offloading places network transfer and scheduling delay on the robot's critical path. Measurements across on-board, edge, and cloud platforms show that such costs can severely degrade accuracy~\cite{pohland2026offloadoverloadplatformmeasurement}. 

When serving a fleet, requests from multiple robots compete for accelerators and may involve heterogeneous models or multi-stage perception, reasoning, and action pipelines. As a result, minimizing individual inference latency need not maximize the number of robot tasks completed within their requirements. Earlier work addresses this through shared GPU-pool execution, robotics-aware pipelines, and factory-level scheduling objectives~\cite{jiang2026rosaroboticsfoundationmodel}. These characteristics make Physical AI serving an end-to-end optimization problem, where serving decisions must account for their impact on physical execution, task success, and ultimately the task completion rate across the robot fleet.

%% file: sec_motivation.tex
\section{Towards dynamically choosing model components for physical AI inference}
\label{sec:motivation}

% \subsection{Static choice of inference model is wasteful}

Today's Physical AI inference systems typically use a single model (\eg VLA, WAM)~\cite{jiang2026rosaroboticsfoundationmodel, dai2026kairosscalableservingphysical} across all stages of a long-horizon robotic task, despite their heterogeneous computational and reliability requirements. Using an expensive model wastes computation on simpler stages, increasing end-to-end task completion latency. Conversely, using a cheaper model may fail to execute more complex stages, reducing task success rates and potentially compromising safety. Achieving high task success rates at low computational cost requires selecting the appropriate model for each stage of the task.

\begin{figure}[t]
    \centering
    \includegraphics[width=0.99\linewidth]{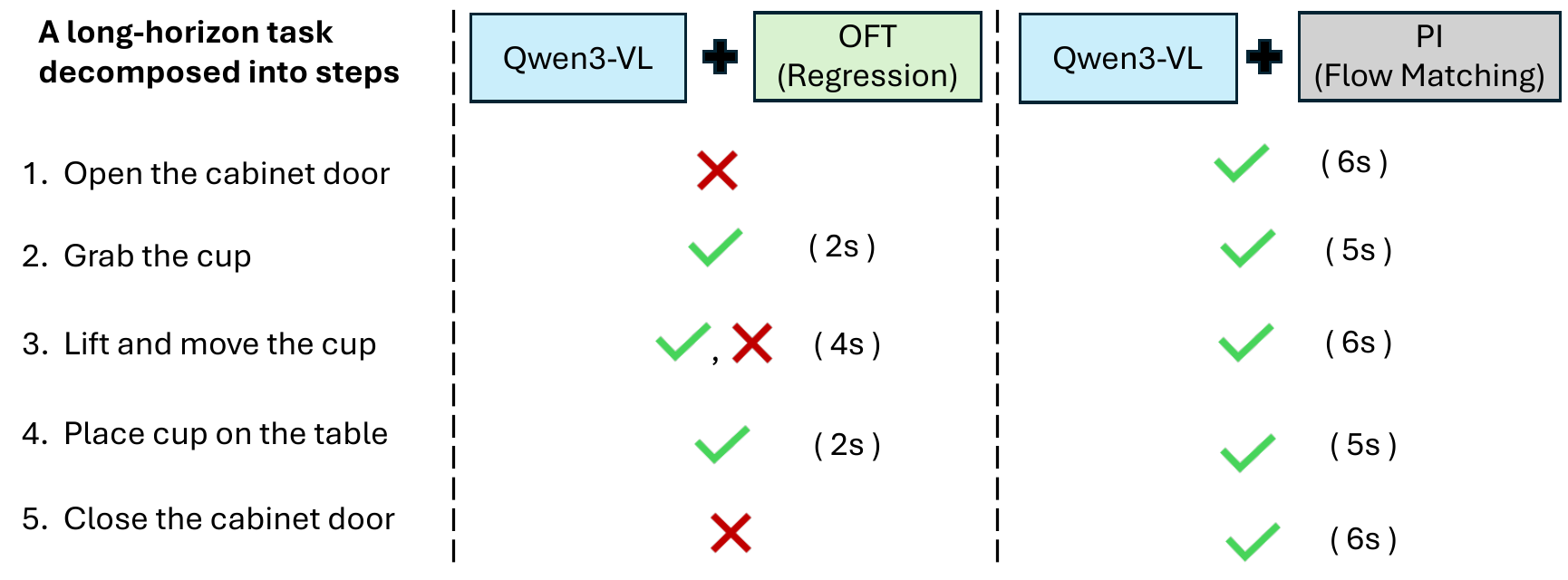}
    \caption{Varying the model (VLA) across independent stages of a long-horizon task from the LIBERO benchmark}
    \label{fig:model_choice}
\end{figure}

We illustrate this in Figure \ref{fig:model_choice}. We choose a long-horizon task from the LIBERO~\cite{liu2023libero} benchmark and evaluate the success and latency of two VLAs of different cost, a) a Qwen-3VL with a cheaper OFT action head and b) a Qwen-3VL with an expensive PI action head. We evaluate each stage of the overall task independently to check for successful completion. The cheaper VLA reliably completes only stages 2 and 4 of the overall task (it only completes stage 3 in some iterations), and thus fails to complete the entire task. The more expensive VLA reliably completes all stages of the task, however it has $2.5 \times $ higher latency for the stages which the cheaper VLA could also complete. Thus, to successfully complete long-horizon tasks at the lowest possible latency (cost), we need a way to choose models dynamically, within the different stages of the long-horizon tasks.

\begin{figure}[t]
    \centering
    \includegraphics[width=0.99\linewidth]{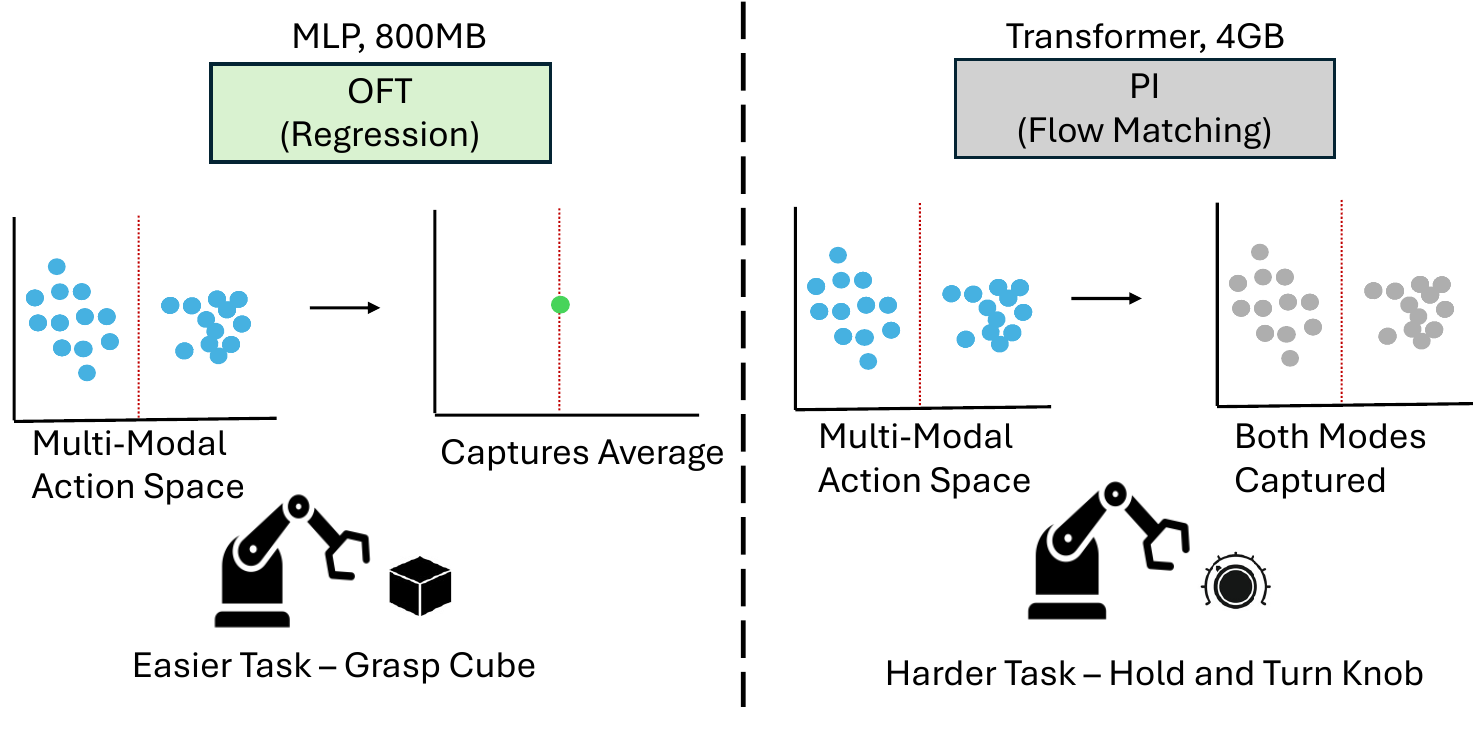}
    \caption{Action heads with different architectures can generate different range of actions and task success}
    \label{fig:action_heads}
\end{figure}

\mypara{Action heads have a large impact on task success}Several Physical AI model architectures (\eg VLAs, WAMs) consist of two distinct components: a generalist backbone responsible for perception and task understanding, and an action head responsible for generating robot actions. Action heads differ in their expressiveness and computational requirements, making them suitable for tasks of varying complexity. For instance, simple regression-based heads predict deterministic actions but tend to average across multiple valid action modes, whereas more expressive architectures, such as flow-matching heads, can capture multi-modal action distributions required for more complex tasks. We illustrate a contrasting example between two action heads in Figure \ref{fig:action_heads}, where a complex flow-matching transformer head can perform fine-grained motor movements such as grasp and rotation.

\begin{figure}[t]
    \centering
    \includegraphics[width=0.99\linewidth]{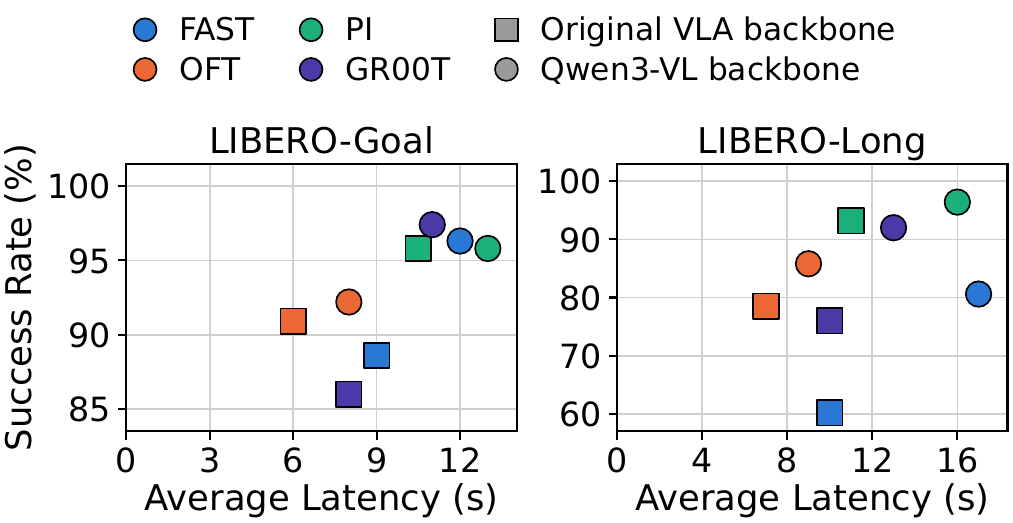}
    \caption{Task success vs latency tradeoffs aggregate over a fleet of mixed long-horizon tasks across different VLAs}
    \label{fig:dyanmic}
\end{figure}

\mypara{The resource efficiency is \emph{worse} over a fleet of robots}The cost of using a fixed model for all stages across all a fleet of long-horizon tasks further compounds the latency-accuracy tensions. We illustrate this in Figure \ref{fig:dyanmic}, on two subsets of the LIBERO benchmark, LIBERO-Goal and LIBERO-Long. We measure the effect across the tasks, with the choice of two static models (VLAs), one with the original backbone and one with a common backbone (Qwen3-VL) across action heads, namely OFT (regression), GR00T (diffusion), PI (flow-matching) and FAST (autoregressive). For LIBERO-Goal, VLAs with OFT (regression) heads have similar success rates at $1/2$ the average latency of the PI head. In contrast, for LIBERO-Long, VLAs PI (flow matching) heads is the better choice for most of the tasks. This further motivates that for larger fleets of robot tasks, it becomes \emph{essential} to choose the appropriate model for each stage of the long-horizon task.

\mypara{Dynamically choosing the \emph{entire} model is expensive} Stage-specific model selection necessitates efficiently managing a diverse set of models. One approach is to load models into GPU memory on demand. However, limited CPU--GPU interconnect bandwidth makes model switching expensive (\eg transferring an 8 GB model over a PCIe Gen4 $\times$16 link at 25 GB/s takes approximately 320 ms). Given typical action-chunk inference latencies of 50-200 ms~\cite{black2025realtime}, a single model switch can span multiple inference cycles. This leads to stalling in robot execution upon exhaustion of buffered actions and increases end-to-end task completion latency. 

Alternatively, keeping all models resident in GPU memory avoids loading delays. However, given the limited memory capacity of many GPUs serving Physical AI workloads, the increased model memory footprint leaves less memory available for batching inference requests, thereby reducing fleet-wide task completion rates. For example, storing four 5B-parameter VLAs in BF16 consumes 40 GB of the 48 GB GPU memory available on an NVIDIA L40S, a typical GPU architecture used for Physical AI inference~\cite{hosseinkhani2026imle}. This leaves extremely little memory capacity on the GPU to serve the larger fleets of robots and often wastes memory with underutilized models.

\mypara{Structure of models used for physical AI can be leveraged to make dynamic selection more efficient} Physical AI models offer opportunities for component reuse, as several models may share common components (\eg vision encoders, Vision Language Model or World Model backbones). This motivates a model architecture that eliminates redundant components through sharing while dynamically selecting specialized components at inference time (\eg action heads). Such an architecture preserves the benefits of model specialization while improving resource efficiency, enabling higher task completion rates across robot fleets. However, translating these 
architectural benefits into higher fleet-wide task completion rates 
requires rethinking how model components and inference requests 
are managed by the serving system.

\mypara{New opportunities for improved system efficiency} Dynamic component selection, coupled with the structure of long-horizon 
robotic tasks, presents a variety of new opportunities for serving system optimizations. 
Under limited GPU memory, selectively managing component residency 
allows the system to balance inference concurrency against component 
loading overheads. Dependencies within long-horizon tasks and model 
components across robots enable selective retention and 
prefetching of components, minimizing unnecessary swaps. Further, 
heterogeneity in task execution times and dependencies enables task 
prioritization based on remaining completion times. These opportunities 
motivate jointly optimizing component memory management and inference 
scheduling to minimize execution stalls and maximize fleet-wide 
task completion rates.

% \subsection{Training an composed model is challenging}

% \begin{itemize}
%     \item MoA router needs to have a penalty for completing the task accurately with an expensive action head

%      \item Training data mix is very important
    
%      \item Other things like warmup, load balancing loss etc.
    
% \end{itemize}

%% file: sec_design.tex
\section{Mixture of Components (\name): A Composable Model Architecture}
\label{sec:design}

We introduce Mixture of Components (\name), a realization of a composable architecture for physical AI inference models, which consists of the following two components -

\begin{itemize}
    \item \name model architecture (\S\ref{ssec:moa_architecture}) -  A composed model for physical AI with a shared backbone and multiple specialized action heads. Our current \name model has an \emph{inbuilt} trained routing layer that, at inference time, selects an action head based on its ability to successfully complete the milestone at minimal inference latency.
    \item \sysname: A serving system that exploits the composability of \name by selectively managing action head residency in GPU memory (\S\ref{ssec:head management}) on limited GPU HBM deployments and jointly scheduling inference requests (\S\ref{ssec:scheduler}) to minimize execution stalls and maximize task completion rates across a fleet of robots carrying out long-horizon tasks.
\end{itemize}

\begin{figure}[t]
    \centering
    \includegraphics[width=0.99\linewidth]{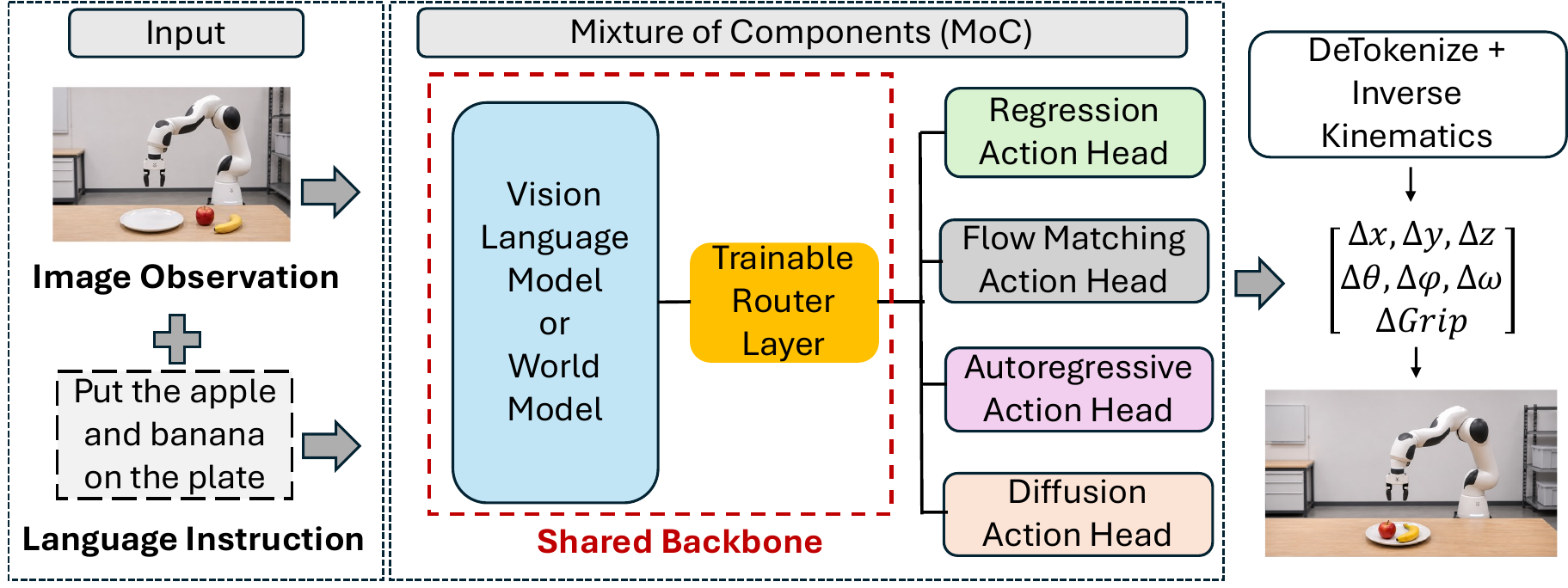}
    \caption{Our current \name model architecture: A shared backbone with  inbuilt routing and multiple action heads}
    \label{fig:moa_arch}
\end{figure}

\begin{figure*}[t]
    \centering
    \includegraphics[width=0.95\linewidth]{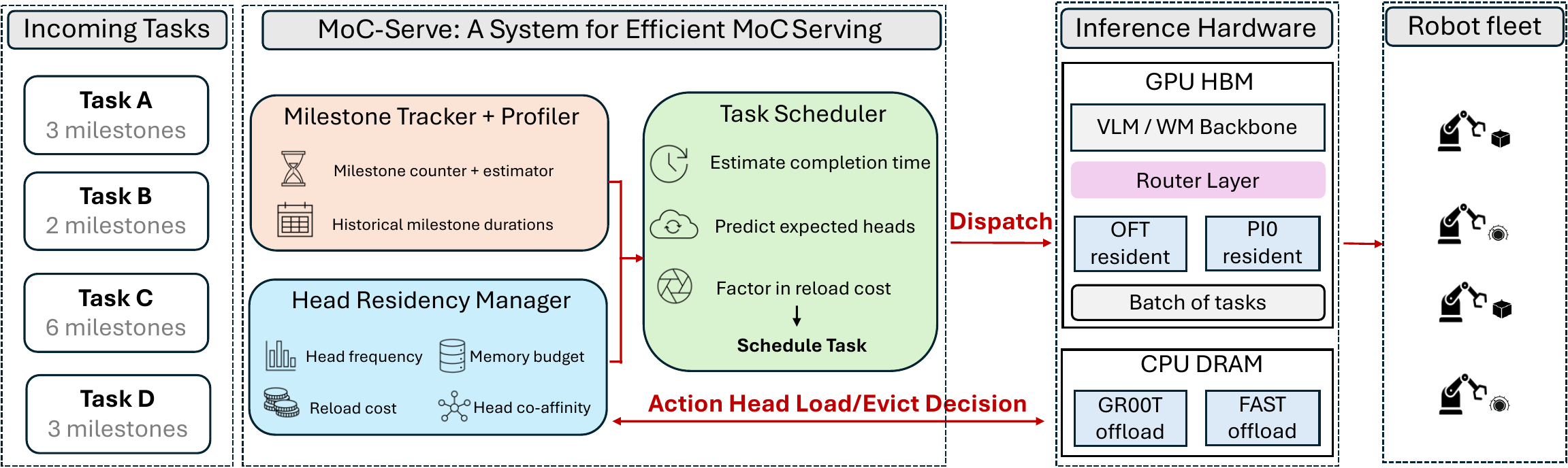}
    \caption{\sysname: A serving system to efficiently serve and utilize the \name model for robot fleets}
    \label{fig:moa_system}
\end{figure*}

\subsection{Building and training the \name model}
\label{ssec:moa_architecture}

\mypara{Model architecture and training} As an alternative to deploying multiple VLAs or WAMs independently, \name decouples environment perception from action generation by sharing a single  VLM/WM backbone across a set of heterogeneous action heads. Given visual image/video inputs and a natural language task instruction, the backbone produces a shared representation that serves as input to the action heads (Figure \ref{fig:moa_arch}). This reduces redundant backbone computation and weight storage. These heads have different action-generation architectures, including regression, diffusion, flow matching, and autoregressive decoding, and differ in their model sizes, compute requirements, and action-generation capabilities.

Long-horizon robotic tasks consist of multiple sub-tasks, which we refer 
to as \emph{milestones}, that must be completed sequentially or according 
to a graph of dependencies. These milestones have heterogeneous 
computational and reliability requirements. At inference time, \name 
dynamically selects the top-$k$ action heads based on the routing scores 
as the robot progresses through these milestones. The \emph{key principle} is to train the router to select the least computationally expensive heads that can achieve  the required action-generation accuracy, rather than sacrificing accuracy for efficiency. 

For instance, lightweight regression heads may achieve the same success rates as more expensive generative heads on certain milestones, while others may require more expressive heads. These associations emerge directly from 
training rather than manually specified rules about milestone complexity 
or head capabilities. By exploiting this heterogeneity, the \name model avoids unnecessary computation without compromising  task success rates. Furthermore, sharing the backbone reduces memory usage and switching overheads relative to independently serving multiple specialized VLAs or WAMs.

\mypara{Why the \name \emph{can jointly be trained} with multiple action heads}Joint training is enabled by the separation of perception and action
generation: the shared backbone learns the task and environment semantics, while heterogeneous action heads learn different
action-generation capabilities, arising from architectural differences.
Using training trajectories spanning diverse milestones \name jointly fine-tunes the backbone, router, and action heads through behavior cloning~\cite{ross2011bc} via supervised fine-tuning (SFT)~\cite{ouyang2022sft}. The objective of training the \name is \emph{not} an \emph{accuracy-cost tradeoff}, but is to prioritize accuracy and save compute, if it does not compromise accuracy.

The router learns relationships between milestones and suitable heads from trajectories directly during training without explicit assignments. We augment the training objective with a \emph{load-balancing} loss to prevent routing collapse and a \emph{cost-aware loss} to discourage choosing expensive action heads when cheaper ones achieve comparable accuracy.

\mypara{The cost of training an \name model is not \emph{significantly} greater than training individual models} While jointly training multiple action heads increases the resource requirements of a single training run, it avoids repeatedly training the model backbone for each action head. To quantify this, we train an \name with four heterogeneous action heads (regression (OFT~\cite{kim2025oft}),
diffusion denoising (GR00T~\cite{nvidia2025groot}),
action-expert-based flow matching (PI~\cite{black2025pi0}),
and autoregressive decoding (FAST~\cite{pertsch2025fast})) and compare it against four independently trained VLAs, using the same
Qwen-3-VL-4B backbone and the same LIBERO benchmark training dataset. 

The current \name requires two A100 (80GB) GPUs to train compared to one A100 GPU per individual VLA model, and it converges in 80K training steps, compared to a cumulative 240K steps (50K OFT, 30K GR00T, 80K PI0, 80K FAST) for the individual VLAs. Thus, despite requiring twice as many GPUs per training run, \name requires 1.5$\times$ fewer aggregate GPU-steps to train all four action heads. This demonstrates that the benefits of \name at inference time need not come at the expense of substantially higher training costs.

\mypara{The \name is a practical instance of a composable model} In this work, we focus on sharing one backbone across heterogeneous action heads. However, the design of composable models extends beyond action heads. Currently, \name's model allows different individual backbones and multiple action heads to be composed, based on the requirements of individual milestones. To our knowledge, this is the first work to exploit such composability arising from compute-reliability tensions occurring within long-horizon physical AI tasks.

We focus on \name as the first practical realization of this design and leave
the exploration of composing multiple backbones and multi-level routing within a model to future work. However, realizing the maximum efficiency of composable models requires a serving system (\sysname (Figure \ref{fig:moa_system})) that can exploit dynamic component selection while managing the associated resource and scheduling challenges.

\begin{figure}[t]
    \centering
    \includegraphics[width=0.99\linewidth]{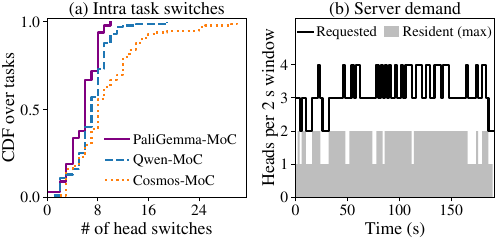}
    \caption{Analysis on requested action heads over concurrent tasks from LIBERO (see \S\ref{ssec:evaL_setup} for benchmark details)}
    \label{fig:moa_head_behaviour}
\end{figure}

\subsection{Action head management with \sysname}
\label{ssec:head management}

\myparaq{Which action heads should stay on the GPU} While our \name model eliminates redundant VLM backbones, keeping all action heads  resident on the GPU reduces the memory available for batched inference 
requests across robots, especially on deployments with limited GPU HBM. A strawman solution is to offload an action head  to CPU memory when it is not in use. However, this can incur frequent CPU-to-GPU transfers as robots progress through different milestones, outweighing the latency savings of specialized action heads. 

We demonstrate the need for efficient action head management
in Figure~\ref{fig:moa_head_behaviour}. Across three \name models ( \S\ref{ssec:evaL_setup}), action heads are switched multiple times across milestones of individual tasks (6-(a)), making on-demand head loading expensive. We set an action head memory budget of 4 GB (sufficient to accommodate the largest action head) to emulate memory-constrained deployments, as GPU memory must also be reserved for the backbone and batched inference. Across concurrent robot tasks, the number of distinct action heads requested within a 2-second window frequently exceeds the number that can remain resident under this budget (6-(b)).

Given this, the \emph{key question} becomes which action heads should remain resident on the GPU for a limited memory budget. \sysname  keeps the shared backbone and router resident on the GPU and selectively evicts action heads to free up memory for concurrent inference. We build on the \emph{observation} that not all heads are equally expensive to evict and load: heads which are frequently used, expensive to reload, or likely to be used alongside other heads within milestones or tasks are more beneficial to retain, to prevent stalls in execution.

\mypara{Co-affinity-aware action head management} Our serving system, \sysname exploits three properties of action head usage to make eviction 
decisions: (1) \emph{usage frequency}, which captures how frequently a 
head is selected by the router; (2) \emph{reload cost}, which captures 
the latency of transferring a head from CPU to GPU memory over the PCIe interface; and 
(3) \emph{co-affinity}, which captures how frequently groups of action 
heads are used within the same long-horizon task.

Algorithm~\ref{alg:head_management} combines these properties into a 
residency score for each resident head, computed as a weighted sum of 
its usage frequency, reload cost, and cumulative co-affinity with other 
resident heads. When a requested head does not fit within the GPU 
head-memory budget, \sysname greedily evicts the head with the lowest 
residency score and recomputes the scores until sufficient memory is 
available. Unlike eviction policies that consider heads independently, 
this allows \sysname to retain groups of heads that are likely to be used 
together, reducing future switching overheads while preserving GPU 
memory for inference concurrency.

\mypara{Minimizing action head transfer overheads} To reduce the overhead of swapping action heads, \sysname maintains persistent copies of head parameters and buffers in pinned CPU memory. Since model weights remain unchanged during inference, eviction requires releasing GPU storage and copying back only mutable buffers. Pinning the CPU copies further reduces loading overheads by enabling direct DMA transfers without intermediate memory staging. Finally, \sysname performs
transfers asynchronously to overlap action head loading and eviction with ongoing inference.

While these optimizations reduce the overhead of individual head switches, frequent switches can still stall task execution. Reducing unnecessary
head switches and hiding the loading latency of unavoidable ones requires coordinating task scheduling with anticipated head demands. This motivates jointly designing the inference scheduler and the action head management subsystem (\S\ref{ssec:scheduler}).

\begin{algorithm}[t]
\caption{Co-affinity-aware head management}
\label{alg:head_management}
\small
\begin{algorithmic}[1]
\REQUIRE Requested head $h^*$, resident heads $R$,
         GPU head-memory budget $B$
\REQUIRE Head sizes $m_h$, usage frequencies $f_h$,
         reload costs $c_h$, co-affinities $a_{h,g}$
\ENSURE Updated resident head set $R$

\IF{$h^* \in R$}
    \STATE \textbf{return} $R$
\ENDIF

\WHILE{$\sum_{h \in R} m_h + m_{h^*} > B$}
    \FOR{$h \in R$}
        \STATE $S_h \gets \alpha f_h + \beta c_h
            + \gamma \sum_{g \in R \setminus \{h\}} a_{h,g}$
    \ENDFOR
    \STATE $h_{\mathrm{evict}} \gets
        \arg\min_{h \in R} S_h$
    \STATE $\mathrm{EvictToCPU}(h_{\mathrm{evict}})$
    \STATE $R \gets R \setminus \{h_{\mathrm{evict}}\}$
\ENDWHILE

\STATE $\mathrm{LoadToGPU}(h^*)$
\STATE $R \gets R \cup \{h^*\}$
\STATE \textbf{return} $R$
\end{algorithmic}
\end{algorithm}

\subsection{\sysname's \emph{joint} task scheduler with action head management}
\label{ssec:scheduler}

\mypara{Exploiting long-horizon task structure for efficient scheduling}
To maximize task completion rates across a robot fleet, an intuitive
approach is to prioritize tasks that are expected to finish faster rather
than serving tasks in their arrival order (FCFS). \sysname decomposes
long-horizon tasks into a graph of milestones derived from their
natural-language instructions\footnote{While
many detailed long-horizon task instructions naturally allow milestone decomposition from task descriptions, open world tasks which do not can be decomposed through an initial model call or using an external LLM.}, exposing the dependencies and remaining work associated with each task. Prior systems in adjacent fields have exploited similar structures to improve end-to-end performance: cluster-scheduling systems like Tetris~\cite{grandl2014tetris}
prioritizes jobs based on their remaining resource demands, while
LLM system schedulers like Parrot~\cite{lin2024parrot} leverages dependencies across requests for application-level scheduling. 

However, unlike earlier systems,
the compute required for each milestone in \name is not
determined by the task structure alone, as the choice of action head
depends on the robot's observations and the router's selection at runtime. Thus, neither the
number of milestones nor their dependencies alone provide
a reliable basis for shortest-remaining-time-first scheduling.
Instead, \sysname profiles historical executions of milestones under
different model configurations and uses their \emph{median execution
durations} to estimate the remaining execution time of each task. We use the historical median as a robust estimate, since the
diversity in possible execution trajectories and retries in open world
long-horizon robotic tasks makes precise runtime prediction inherently difficult~\cite{huang2023inner,staniaszek2025time}.

\begin{figure}[t]
    \centering
    \includegraphics[width=0.99\linewidth]{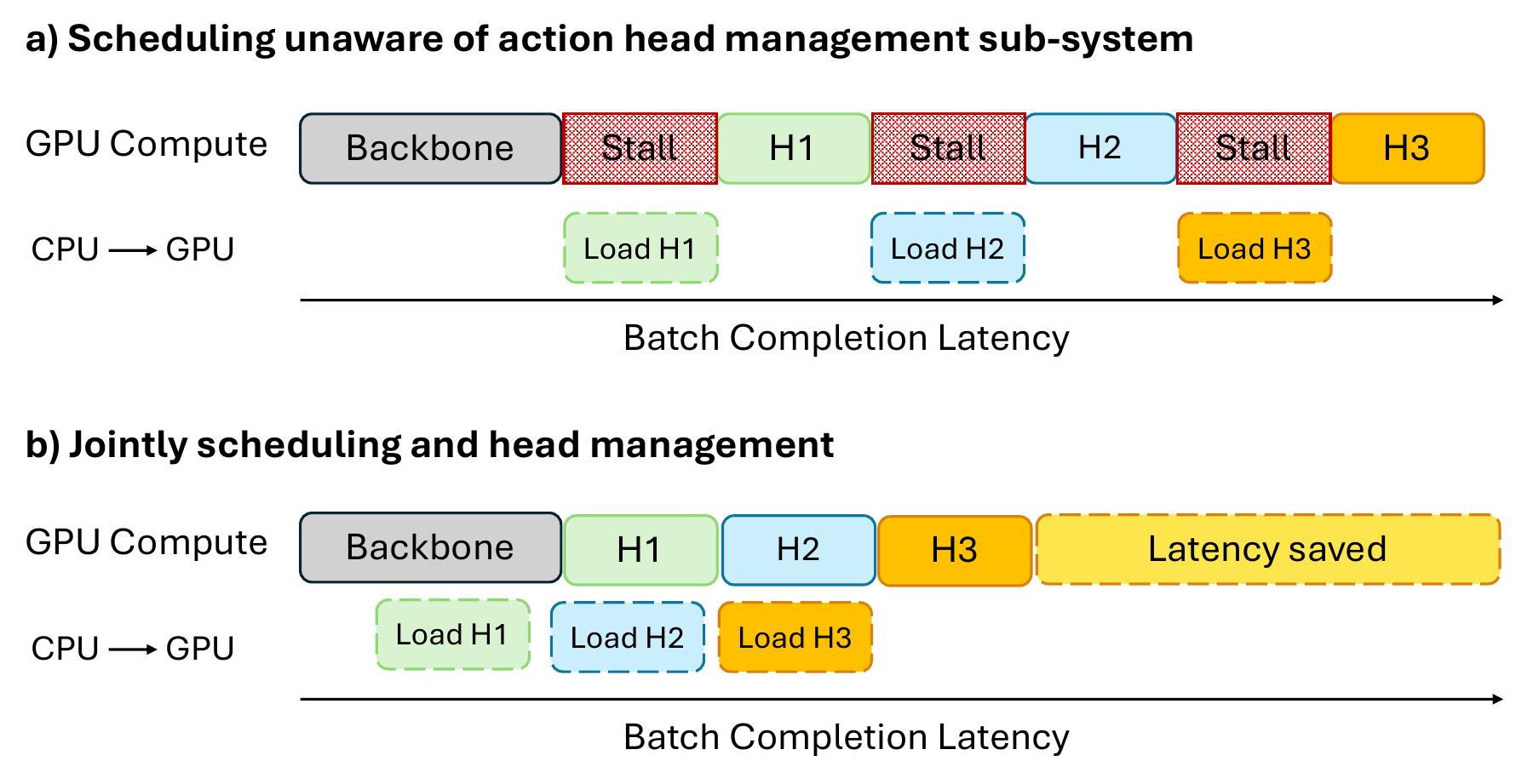}
    \caption{\sysname performs joint scheduling to prevent contention with the action head management subsystem }
    \label{fig:moa_joint}
\end{figure}

\mypara{Why joint scheduling and action head management is needed} Prioritizing tasks solely based on their estimated remaining execution
times can be detrimental, as scheduling shorter tasks may trigger
expensive head swaps (Figure~\ref{fig:moa_joint}) while longer tasks could make progress using already resident heads. Furthermore, admitting a task into an inference batch affects the resource requirements of subsequently admitted tasks.
To prevent such pitfalls, \sysname jointly considers three factors
when constructing an inference batch
(Algorithm~\ref{alg:joint_scheduler}):
(1) the estimated remaining task execution time,
(2) the reload cost of predicted non-resident action heads, and
(3) co-affinity between groups of action heads

As action head choices are not known at arrival time, \sysname needs to predict future action heads which maybe required. \sysname uses an exponentially
weighted moving average (EWMA)~\cite{roberts1959control} predictor over historical head
selections and inter action head co-affinities. We leave the integration of
more sophisticated predictors to future work.
\sysname greedily constructs an inference batch $S$ by assigning
each candidate task $t$ a priority score
\[
    P_t(S) = -\hat{L}_t - \lambda C_t(S) + \mu A_t(S),
\]
where $\hat{L}_t$ is the estimated remaining task execution time,
$C_t(S)$ is the additional head-loading cost incurred by admitting
$t$, and $A_t(S)$ captures the co-affinity of its predicted head
with resident heads and those required by tasks already admitted
to $S$. The priorities are recomputed after each admission to
work along with the changing resource requirements of the batch. After executing the shared backbone and routing layer, \sysname
partitions the selected action heads into execution groups
($G_1,\ldots,G_m$), such that the heads within each group can
simultaneously reside in GPU memory. Inference requests routed
to the same head are batched together for execution.

\begin{algorithm}[t]
\caption{Joint scheduling and head management}
\label{alg:joint_scheduler}
\small
\setlength{\algorithmicindent}{1em}
\begin{algorithmic}[1]
\REQUIRE Active tasks $\mathcal{T}$, resident heads $R$,
         head-memory budget $B$, maximum batch size $B_{\max}$
\REQUIRE Estimated remaining task durations $\hat{L}$,
         reload costs $c_h$, co-affinities $a_{h,g}$
\ENSURE Completed tasks and updated head residency

\WHILE{$\mathcal{T} \neq \emptyset$}
    \STATE $S \gets \emptyset$
    \WHILE{$|S| < B_{\max}$ \AND some $t \in \mathcal{T}
           \setminus S$ has a pending request}
        \FOR{each eligible $t \in \mathcal{T} \setminus S$}
            \STATE $P_t(S) \gets
                -\hat{L}_t - \lambda C_t(S) + \mu A_t(S)$
        \ENDFOR
        \STATE $S \gets S \cup
            \{\arg\max_{t \text{ eligible}} P_t(S)\}$
    \ENDWHILE
    \STATE $\mathrm{Prefetch}(\{\hat{h}_t\}_{t \in S})$
        \COMMENT{Overlaps the backbone}
    \STATE $h_t \gets \mathrm{Route}(\mathrm{Backbone}(S))$
        for $t \in S$
    \STATE $(G_1,\ldots,G_m) \gets
        \mathrm{PlanGroups}(\{h_t\}_{t \in S}, R, B)$
    \FOR{$\ell = 1$ \TO $m$}
        \STATE Wait for $G_\ell$
        \IF{$\ell < m$}
            \STATE $\mathrm{Prefetch}(G_{\ell+1})$
        \ENDIF
        \FOR{$h \in G_\ell$}
            \STATE $\mathrm{Execute}(h,\{t \in S : h_t = h\})$
        \ENDFOR
        \STATE Update $R$
    \ENDFOR
    \FOR{$t \in S$}
        \STATE Apply task $t$'s action chunk
        \STATE $\hat{h}_t \gets h_t$
        \STATE Update $\hat{L}_t$, $a_{h,g}$
    \ENDFOR
    \STATE Remove completed tasks from $\mathcal{T}$
\ENDWHILE
\end{algorithmic}
\end{algorithm}

\mypara{Overlapping head loading with inference} In addition to reducing the frequency of action head swaps, joint scheduling creates two more opportunities to hide the loading delay of action heads from the critical path of inference. First, \sysname prefetches predicted action heads while the shared backbone is still executing, by exploiting the computation preceding the actual head selection by the router. Second, once the router's decisions are available, \sysname pipelines
the loading of the action head with the execution of successive groups
($G_1,\ldots,G_m$), prefetching the heads required by $G_{\ell+1}$
while executing $G_\ell$. Both optimizations use the asynchronous
transfer mechanism described in \S\ref{ssec:head management}.
Together, they allow \sysname to overlap action head transfer with 
backbone and action head computation, subject to available GPU memory.

%% file: sec_implementation.tex
\section{Implementation}
\label{sec:implementation}

We implement \name and \sysname in Python, on top of an existing open-source library StarVLA~\cite{starVLA}, which enables building different backbone, action head model pairs. The training and inference modules are built using PyTorch~\cite{paszke2019pytorch}, Transformers~\cite{wolf2020transformers} and Accelerate~\cite{gugger2022accelerate} APIs.

\mypara{Client server policy serving interfaces} We serve trained policies in standalone GPU client-server processes,  decoupling inference from simulator and robot environments.  A \texttt{PolicyServerWrapper} loads the checkpoint and restores  normalization statistics and the default action horizon $T$. Under 
\texttt{torch.inference\_mode()}, it generates normalized actions of  shape $[B,T,D]$ and maps them to physical units using the inverse  training-time \texttt{ComposedModalityTransform}.

Upon connection, the server sends checkpoint, normalization  key, and action/state layout metadata. Each request contains  \texttt{\{type, request\_id, payload\}}, with the payload passed to  \texttt{predict\_action(**payload)}. The synchronous server processes  requests sequentially per connection, while the asynchronous server  decouples I/O from inference using a bounded \texttt{asyncio.Queue} (default size 32) and thread-pool workers. It also supports  admission timeouts (returning \texttt{server\_overloaded}) and request micro-batching.

\mypara{Environment-specific wrappers} Each benchmark uses a thin client-side \texttt{model2\textless{}env\textgreater{}\_interface} wrapper to reproduce train time inputs and execute action chunks. Clients order and resize camera images (e.g., PIL to $224\times224$) and attach instructions. We apply environment specific train-time normalization (e.g., $[\sin s,\cos s]$ for RoboCasa-365 and min-max scaling to $[-1,1]$ for SO-101). The server returns a chunk of $T$ actions per request, of which the robot executes the first $n_{\text{act}} \le T$ before issuing the next request.

Post-processing is environment-specific, based on the simulator and embodiment. For instance, LIBERO binarizes and flips gripper actions while RoboCasa365 splits 12-D actions into end-effector, gripper, base, and mode groups. Real-robot SO-101 clients validate metadata and target-spaces and stop execution on out-of-range actions or excess inference latency.

\mypara{Head management with asynchronous transfers} We build a head manager that maintains persistent, page-locked host  copies of parameters and buffers, deduplicating shared storage.  Pinned memory enables DMA without pageable-memory staging, while  eviction reuses existing host buffers. CPU-GPU transfers use  \texttt{copy\_(..., non\_blocking=True)} on a dedicated CUDA transfer  stream with configurable priority. Only tensor \texttt{.data} storage  moves, preserving \texttt{nn.Parameter} identities, hooks, and 
checkpoint layout. For each action head, we track its residency state  ($\mathrm{CPU}\to\mathrm{load}\to\mathrm{GPU}\to\mathrm{evict}\to
\mathrm{CPU}$), along with load and execution completion events.

The \texttt{prefetch} operation initiates asynchronous host-to-device  copies, while \texttt{wait\_until\_loaded} synchronizes the compute  stream with the corresponding load event. After the last kernel,  \texttt{mark\_executed} records an execution completion event, which  \texttt{evict\_async} uses to defer eviction on the transfer stream  until execution completes. The eviction process only copies mutable buffers back to  CPU memory.

\mypara{Task scheduling and dynamic batching} The scheduler is built on the same client-server serving process.  A producer assigns priorities at arrival and admits jobs into an  \texttt{asyncio.PriorityQueue} through a bounded semaphore  (blocking or dropping on saturation). $N$ consumers execute tasks 
non-preemptively on dedicated threads with server connections,  breaking ties by arrival order.

The asynchronous WebSocket server dynamically batches requests.  A worker collects compatible requests starting with the oldest until it reaches $B_{\mathrm{max}}$ size (default 8) or a wait window $\Delta$ (default 2 ms). Compatibility requires matching  non-image arguments and per-example tensor shapes and incompatible  requests receive priority in the next batch. A single forward pass serves each batch and a single worker serializes head-cache updates. Clients do not maintain state between chunks, hence requests from new and ongoing tasks mix, approximating continuous batching at chunk level granularity.

\mypara{Use of coding agents}Claude Code and GitHub Copilot assisted with the
implementation of \name and \sysname. All research insights, architectural decisions, training methods, and system design choices were conceived by the authors.

%% file: sec_evaluation.tex
\section{Evaluation}
\label{sec:eval}

The key takeaways from our evaluation are:
\begin{itemize}
    \item \textbf{Higher task completion rates with \name:} Across different robotic workloads (simulator and real) and backbones, \name achieves $1.41-2.68\times$ higher task completion rates than static backbone-action head models without increasing action chunk generation latency.

    \item \textbf{Efficient serving of \name with \sysname:} Joint task scheduling and action head management improve task completion rates by $1.38-3.39\times$ while reducing end-to-end task latency by
    $1.26-3.33\times$.

    \item \textbf{Robustness to varying resource and model
    configurations:} \sysname improves task completion rates under GPU memory pressure and the benefits of heterogeneous action head selection persist across different backbones.
\end{itemize}

\begin{figure*}[t]
    \centering
    \includegraphics[width=0.95\linewidth]{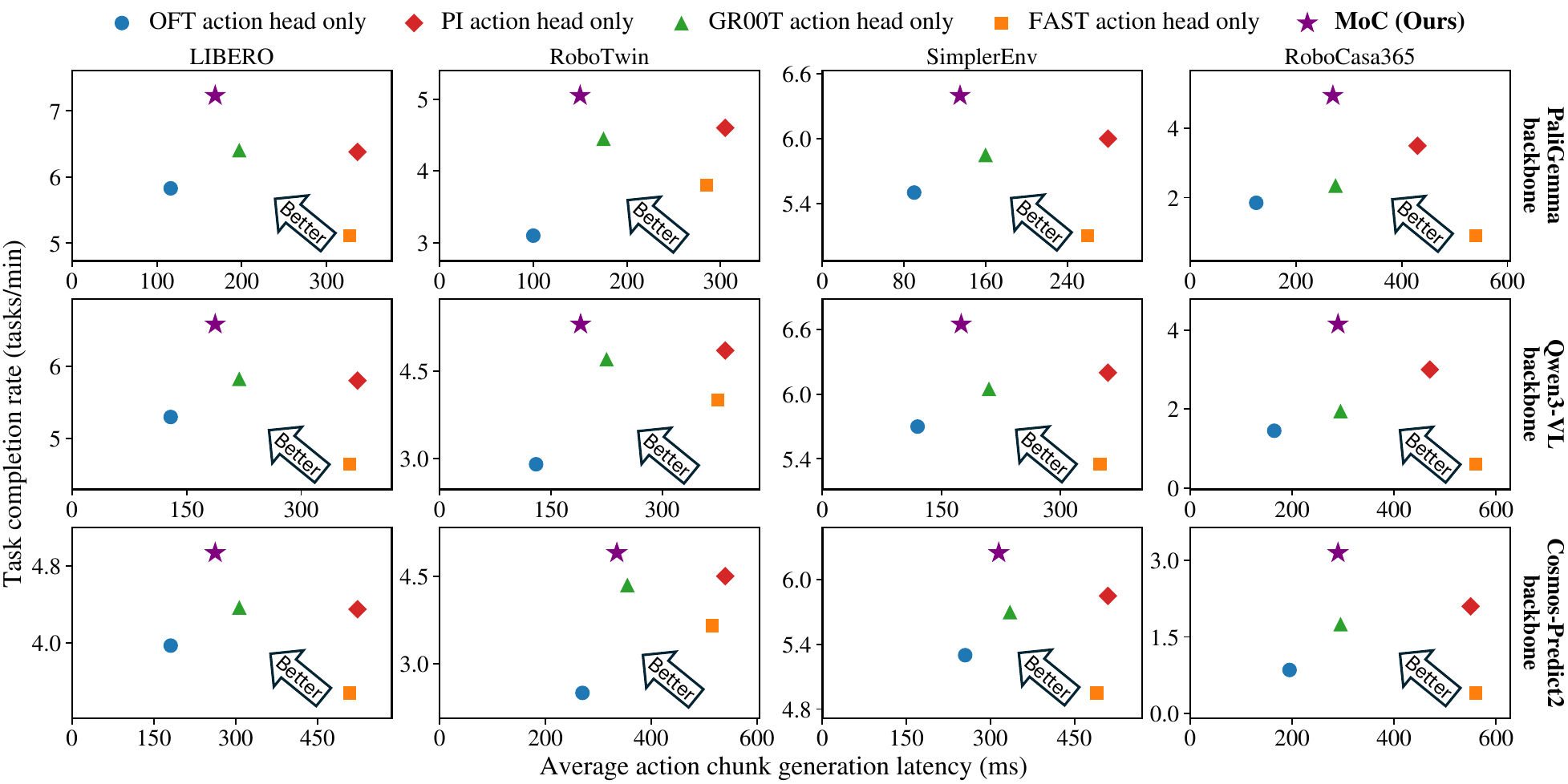}
    \caption{Our \name model improves task completion rate by $1.41-2.68\times$ without increasing generation latency compared to highest accuracy static backbone-action head models}
    \label{fig:eval1}
\end{figure*}

\subsection{Setup}
\label{ssec:evaL_setup}

\mypara{\name backbones and action head selection}We evaluate \name and \sysname across a range of \name configurations,
varying both the action head architectures and backbones.
Specifically, we use 4 action head architectures:
regression (OFT~\cite{kim2025oft}), diffusion (GR00T~\cite{nvidia2025groot}),
flow matching (PI~\cite{black2025pi0}), and autoregressive decoding
(FAST~\cite{pertsch2025fast}). For backbones, we use a
general-purpose Qwen3-VL-4B~\cite{bai2025qwen3vl} VLM, a
fine-tuned PaliGemma-3B~\cite{beyer2024paligemma} VLM for robot tasks, and a Cosmos-Predict2~\cite{nvidia2025cosmospredict2} WAM to evaluate model generalization.

\mypara{Hardware} We run all simulator and trace-driven replay experiments on a Microsoft Azure VM with two NVIDIA A100 80GB GPUs (PCIe 4.0 $\times$16), 48 AMD EPYC 7V13 vCPUs, and 440 GiB of memory, running Ubuntu 24.04, PyTorch 2.6, and CUDA 12.4. We train \name models using both GPUs with CPU offloading via DeepSpeed~\cite{rasley2020deepspeed}. For inference evaluation, we dedicate one GPU to model serving and the other to the simulator, with simulator processes running on the CPUs.

For real-world SO-101 experiments, we use an NVIDIA DGX Spark which has a GB10 Blackwell GPU and a 20-core Arm CPU, sharing 128 GB of unified LPDDR5x memory, running Ubuntu 24.04, PyTorch 2.13, and CUDA 13.0. The CPU-based robot client (LeRobot 0.4.2) controls the SO-101 arm over a USB serial interface and captures 640$\times$480 frames at 30 FPS with two cameras (top-down and wrist-mounted). The client executes each server-generated chunk of 8 joint-position targets at 30 Hz before requesting the next chunk.

\mypara{Datasets and tasks} We evaluate \name and \sysname on robotic tasks spanning different task complexities, execution horizons, environments, and robot embodiments.

\begin{itemize}
    \item \textbf{LIBERO (Simulator)}~\cite{liu2023libero}:
    Manipulation tasks using a Franka Panda arm in simulated kitchen,
    living room, and study environments. Tasks involve spatial
    reasoning, object manipulation, and long-horizon execution.

    \item \textbf{RoboTwin (Simulator)}~\cite{chen2026robotwin}:
    Bimanual manipulation tasks using a dual-arm ALOHA AgileX robot
    in simulated tabletop environments. Tasks include object handovers,
    stacking, and coordinated dual-arm manipulation.

    \item \textbf{SimplerEnv (Simulator)}~\cite{li2024simpler}:
    Manipulation tasks using Google Robot and WidowX embodiments
    in simulated tabletop and kitchen environments. Tasks include object grasping, placement,
    and drawer manipulation.

    \item \textbf{RoboCasa365 (Simulator)}~\cite{nasiriany2026robocasa365}:
    A benchmark comprising atomic and composite tasks in
    simulated kitchen environments, using a movable, mounted Franka Panda arm. Tasks include food preparation,
    cleaning, and object organization.

    \item \textbf{SO-101 (Real)}~\cite{so101}:Real-world manipulation tasks using an SO-101 robot arm in
    a tabletop environment. We consider two tasks of varying
    complexity: (1) grasping and lifting a green cuboid, and
    (2) grasping the cuboid, rotating it by $90^\circ$, placing
    it, and releasing it.
\end{itemize}

\mypara{Baselines}
We consider three classes of baselines to independently evaluate
the benefits of the \name architecture, action-head management,
and joint inference scheduling.

\begin{itemize}
    \item \textbf{Individual models.}
    We compare \name model performance against multiple independently trained models, each comprising a backbone and a single action head. This comparison evaluates the benefits of dynamic
    action-head selection and backbone sharing.

    \item \textbf{Action-head management.}
    We compare our head eviction policy against LRU and
    LFU~\cite{lee2001lrfu}, which evict heads based on access
    recency and frequency, respectively, and
    S3-FIFO~\cite{yang2023s3fifo}, a recent eviction policy
    that uses three FIFO queues to distinguish frequently reused
    objects from those unlikely to be reused.
    The baselines operate under the same GPU head-memory budget
    but do not explicitly account for heterogeneous head reload
    costs or inter-head co-affinities.

    \item \textbf{Inference scheduling.}
    We compare our scheduler against three policies:
    (1) FCFS, the default scheduling policy in LLM serving
    systems such as vLLM~\cite{kwon2023efficient} and SGLang~\cite{zheng2024sglang}, which admits
    inference requests in arrival order;
    (2) Parrot-style scheduling~\cite{lin2024parrot}, which
    exploits task structure by prioritizing tasks with fewer
    remaining milestones; and
    (3) Tetris-style scheduling~\cite{grandl2014tetris},
    which prioritizes tasks based on their estimated remaining
    execution times.
    Unlike \sysname, these scheduling baselines do not jointly
    optimize inference scheduling and action-head residency.
\end{itemize}

\mypara{Evaluation Setup}The \name model is evaluated directly on the simulator benchmarks and real SO-101 robot tasks. For evaluating \sysname under concurrent requests, we use perform a trace-driven evaluation over a mixture of episodes collected from both the simulator and the real world robot tasks, as co-locating multiple simulator instances on the GPU can
distort execution timing and task accuracy, and physical robots fleets are expensive to scale. 

We execute each task in separately on a physical robot and in a single simulator instance, and record the observation–inference–execution sequence. At evaluation time, we replay these traces concurrently, issuing requests at their recorded action indices to preserve the original execution behavior. Similar to prior work~\cite{dai2026kairosscalableservingphysical, ray2025metis}, we sample task traces and generate arrivals using a using a Poisson distribution with varying arrival rates to emulate different load conditions.

\subsection{End to end performance}
\label{ssec:eval_endtotend}

In this section, we evaluate performance of the \name and \sysname on the objective of increasing task completion rates. Similar to prior work, we define the task completion rate over a fleet of robots as the number of tasks \emph{successfully completed} per minute (wall-clock time) ~\cite{wen2026motionserve, black2025realtime}.

\mypara{\name achieves higher task completion rates across long-horizon tasks} Figure \ref{fig:eval1} shows the performance of the \name models with different backbones combined with the set of 4 architecturally different action heads, namely regression (OFT~\cite{kim2025oft}), diffusion (GR00T~\cite{nvidia2025groot}),
flow matching (PI~\cite{black2025pi0}), and autoregressive decoding
(FAST~\cite{pertsch2025fast}, compared to individual backbone action head models. Across all 4 simulator benchmarks, tasks are sent at a Poisson arrival rate of 1 task/s. \name achieves $1.41-2.68\times$ higher task completion rates without increasing the action chunk generation latency. 

\name's improved task completion rate stems from its architecture. For simpler milestones, it routes to cheaper action heads which complete them without sacrificing accuracy, and routes to expensive action heads for harder one. In contrast, static backbone action head models, either waste compute on simpler tasks by always choosing action heads or compromise accuracy on harder tasks by always choosing cheaper ones.

\begin{figure}[t]
    \centering
    \begin{subfigure}[t]{0.49\linewidth}
        \centering
        \includegraphics[width=\linewidth]{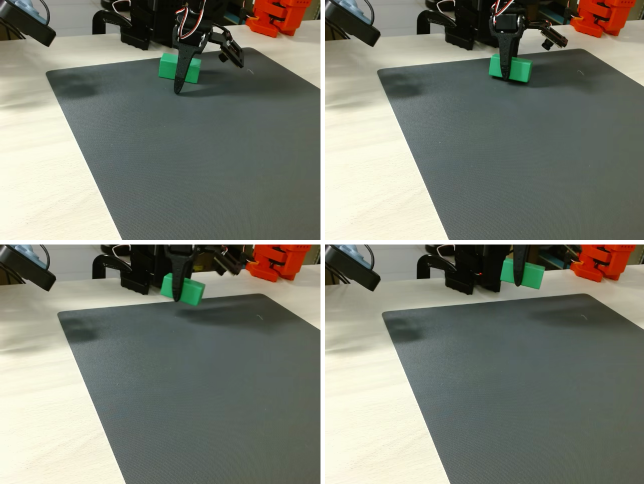}
        \caption{Grasp and pickup}
        \label{fig:eval2}
    \end{subfigure}
    \hfill
    \begin{subfigure}[t]{0.49\linewidth}
        \centering
        \includegraphics[width=\linewidth]{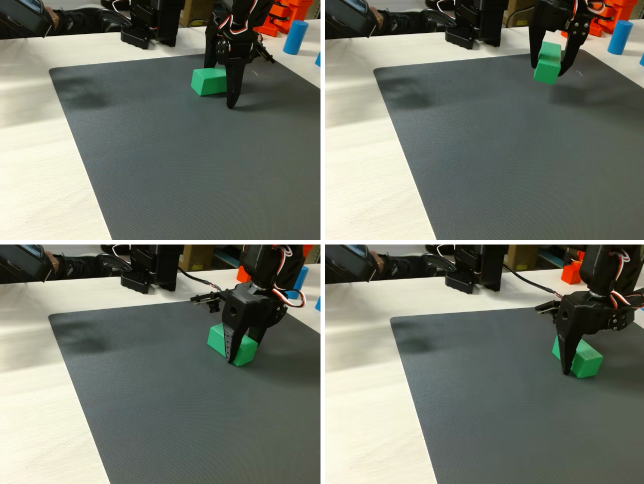}
        \caption{Grasp, pick, rotate and place}
        \label{fig:eval3}
    \end{subfigure}
    \caption{\name's task success on (PaliGemma backbone) on real-world SO-101 robotic tasks (\href{https://anonymous.4open.science/r/SO-101-VideoDemos-66F2/}
{Anonymized video demos})}
    \label{fig:real_world}
\end{figure}

We additionally demonstrate the performance of \name on tasks using a real SO-101 robotic arm in Figure \ref{fig:real_world}, where the \name model uses the PaliGemma backbone. The first task (a) is \emph{Grasp and pick up the green cuboid}, is a relatively simple task, an invokes the GR00T head for all milestones in the task. The second task (b) is \emph{Grasp the green cuboid, pick it up, rotate it by $90^\circ$ and place it}, which is a more complex task with fine-grained rotation motor movements, and invokes both the GR00T and PI heads) across its milestones.

\begin{figure}[t]
    \centering
    \includegraphics[width=0.99\linewidth]{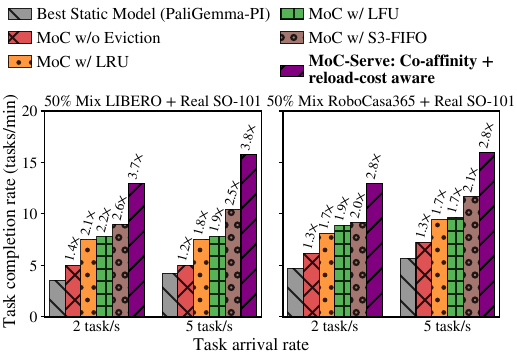}
    \caption{\sysname improves on action head management (results on \name which uses the PaliGemma backbone)}
    \label{fig:eval4}
\end{figure}

\mypara{\sysname achieves higher task completion with efficient action head management} In Figure \ref{fig:eval4}, we measure the the performance of \sysname's action head management policy compared to the baselines. We create a two mixed datasets combining 50\% real SO-101 traces with 50\% individual simulator collected traces (LIBERO and RoboCasa365) for task and embodiment diversity. Compared to the most accurate static backbone, action head model, \sysname improves the task completion rate by $2.77-3.76 \times$, as the static model cannot change the action head on demand. Combining the \name model with other eviction methods such as LRU, LFU and S3-FIFO helps but does not match \sysname, as these are unaware of action head sizes and their co-occurrences. Compared to the strongest baseline S3-FIFO, \sysname still improves task completion rate by $1.37-1.52\times$.

\begin{figure}[t]
    \centering
    \includegraphics[width=0.99\linewidth]{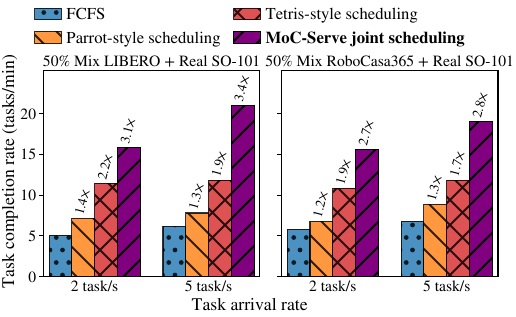}
    \caption{\sysname joint scheduler improves task completion rate (results on \name using the PaliGemma backbone)}
    \label{fig:eval5}
\end{figure}

\begin{figure}[t]
    \centering
    \includegraphics[width=0.99\linewidth]{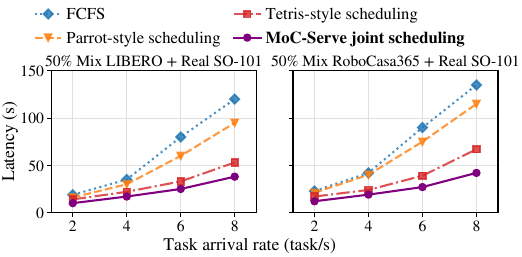}
    \caption{\sysname has lower latency with increased arrival rate (results on \name using the PaliGemma backbone)}
    \label{fig:eval6}
\end{figure}

\mypara{\sysname improves scheduling jointly with action head management}
In Figures~\ref{fig:eval5} and~\ref{fig:eval6}, we measure the performance of \sysname's joint scheduling and action head management policy using the same mixed datasets, 50\% real SO-101 traces combined with 50\% individual simulator collected traces. Compared to FCFS, \sysname improves the task completion rate by $2.69-3.39\times$. While Parrot-style and Tetris-style scheduling account for task dependencies and resource requirements, respectively, they do not jointly account for action head residency and co-affinities, making \sysname better by $1.38-2.69\times$ . Furthermore, as shown in Figure~\ref{fig:eval6}, \sysname achieves higher task completion rates while reducing task completion latency by $1.26-3.33\times$. The latency gap between \sysname and the baselines widens at higher task arrival
rates, which highlights the benefits of jointly scheduling tasks and managing action head residency.

\begin{figure}[t]
    \centering
    \setlength{\abovecaptionskip}{2pt}
    \setlength{\belowcaptionskip}{0pt}
    \begin{minipage}[t]{0.47\linewidth}
        \centering
        \includegraphics[
            width=\linewidth,
            trim={5mm 0mm 5mm 3mm},
            clip
        ]{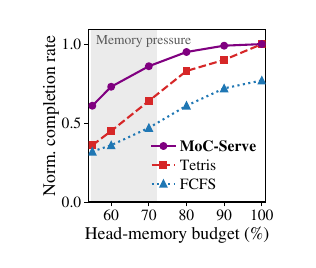}
        \caption{Effect of GPU budget on \sysname}
        \label{fig:eval7}
    \end{minipage}%
    \hfill
    \begin{minipage}[t]{0.47\linewidth}
        \centering
        \includegraphics[
            width=\linewidth,
            trim={5mm 0mm 5mm 3mm},
            clip
        ]{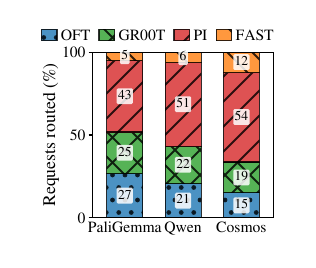}
        \caption{\name's head choices across
        backbones}
        \label{fig:eval8}
    \end{minipage}%
\end{figure}

\begin{figure}[t]
    \centering
    \includegraphics[width=0.99\linewidth]{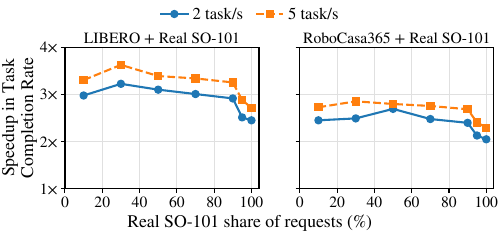}
    \caption{\sysname's performance over varying mixing rates between simulated and real robot tasks}
    \label{fig:eval9}
\end{figure}

\subsection{Sensitivity Analysis}
\label{ssec:eval_sensitivityanalysis}

\mypara{Effect of memory pressure on \sysname's action head management} In Figure~\ref{fig:eval7}, we measure the task completion rate of \sysname and the scheduling baselines while varying the GPU memory budget available for action heads from 55\% (the minimum required to accommodate the largest
action head) to 100\% of their total memory footprint on LIBERO. Under memory pressure ($\leq$70\% of the head-memory budget), \sysname sustains $1.34-1.69\times$ the completion rate of Tetris and $1.83-2.03\times$ that of FCFS, and retains 61\% of its full-budget throughput at 55\% memory by jointly scheduling tasks and managing action head residency. As the memory budget increases, the performance gap between \sysname and Tetris-style scheduling decreases, since more action heads are resident on the GPU. However, even when all action heads fit in GPU memory, \sysname outperforms FCFS by accounting for the task durations when scheduling tasks.

\mypara{Effect of backbone selection on distribution of action head choices}
In Figure~\ref{fig:eval8}, we measure the distribution of requests routed to different action heads across three \name models with different backbones on RoboCasa365. While the choice of backbone affects the distribution of action head selections, all three \name models utilize a diverse set of action heads. In particular, even with more capable backbones (like PaliGemma, our strongest observed backbone), the router does not converge to exclusively using the cheapest action head (OFT), which accounts for only 15-27\% of requests across the three models. This suggests that improving the backbone alone does not eliminate the need for heterogeneous action heads to successfully execute robot tasks at low inference cost.

\mypara{Effect of varying real and simulated task mixes on \sysname} In Figure~\ref{fig:eval9}, we evaluate the robustness of \sysname on varied mixes of robot tasks from the simulators and real robots. We vary 
the fraction of real SO-101 tasks from 0\% to 100\%, with the remaining 
tasks drawn from LIBERO and RoboCasa365 to capture task and embodiment 
diversity. Across both arrival rates and all task mixes, \sysname consistently achieves $1.9-3.8\times$ higher task completion rates, compared to the FCFS scheduling baseline. The slightly lower gains at higher fractions of real robot tasks can be attributed to the relatively simpler tasks and 
environments of our current real-world setup (constrained by hardware availability and budget), compared to to the richer environments and task complexities possible within the considered simulators.

%% file: sec_related_work.tex
\section{Additional Related Work}
\label{sec:related}

\mypara{Physical AI serving systems} Recent systems optimize adaptive execution horizons, chunk-level inference scheduling, multi-model orchestration, and batching opportunities arising from robot execution slack~\cite{dai2026kairos,jiang2026rosa, wen2026motionserve}. These systems complement \name by optimizing the execution and scheduling of selected
action heads. Other works accelerate action generation through diffusion distillation~\cite{prasad2024consistency, wang2024onestep} and adaptive denoising steps~\cite{li2026elegantvla,he2026vlarolling}.
These optimizations are orthogonal to \sysname's action head selection and can be used within individual action heads to further reduce inference latency.

\mypara{LLM and agentic serving systems} Prior systems exploit application-level dependencies to schedule multi-stage LLM and agentic workloads~\cite{lin2024parrot,luo2026agentix, abhyankar2024infercept}, optimize composed model pipelines~\cite{crankshaw2020inferline}, and exploit
sparse expert activation via caching, prefetching, and offloading in MoE models~\cite{xue2024moeinfinity, yu2026finemoe}. \sysname builds on similar principles but exploits temporal dependencies across robot milestones and affinities among action heads to jointly optimize head residency and task scheduling.

\mypara{Model sharing and merging} Prior works reduce memory redundancy in multi-model serving through weight merging and component sharing~\cite{padmanabhan2023gemel,gupta2026sandhi, sheng2024slora}. While these works share components to reduce memory redundancy across existing models, \name shares components to enable efficient selection among heterogeneous action heads, which differ in their ability to accurately execute
individual robotic milestones. Existing model merging techniques can additionally be used within \name and can further reduce its memory footprint.

%% file: sec_conclusion.tex
\section{Conclusion}
\label{sec:conclusion}

This paper introduces \name, a modular architecture for long-horizon physical AI inference that combines a shared backbone with specialized  action heads, and \sysname, a serving system that jointly optimizes  task scheduling and head residency. Across real-world and simulated  robotic workloads, \name and \sysname improve successful task  completion rates by $1.38-3.39\times$ and reduce task completion latency by $1.26-3.33\times$ over existing serving and scheduling baselines.